%% file: main.tex
\documentclass[letterpaper]{article}
\usepackage{aaai2027}
\nocopyright
\usepackage[hyphens]{url}
\usepackage{graphicx}
\usepackage{natbib}
\usepackage{caption}
\usepackage{booktabs}
\usepackage{multirow}
\usepackage{xcolor}
\usepackage{soul}
\usepackage{tikz}
\usetikzlibrary{positioning,fit,backgrounds,calc,arrows}

\title{Silent Blending in Cross-Paradigm Health Agents:\\
Paradigm-Aware Retrieval for Disclosing Disagreement Across\\
Allopathic, Ayurvedic and Fitness Knowledge}

\author{
    Harshul Jain\textsuperscript{\rm 1},
    Parv Khatri\textsuperscript{\rm 1},
    Tanya Sah\textsuperscript{\rm 1},
    Mohammed Abraar\textsuperscript{\rm 2},
    Sreedath Panat\textsuperscript{\rm 2}
}
\affiliations{
    \textsuperscript{\rm 1}Independent Researcher \quad
    \textsuperscript{\rm 2}Vizuara AI Labs\\
    harshuljain1393@gmail.com, khatriparv@gmail.com, tanyasah20@gmail.com, abraar@vizz.vizuara.ai, sreedath@vizuara.com
}

\begin{document}

\maketitle

\begin{abstract}
Health questions often span allopathic medicine, Ayurveda and fitness
advice. An agent that retrieves from all three can merge their disagreeing
positions into one confident answer without saying so; we call this
\emph{silent blending}. We test whether tracking each passage's paradigm
helps disclose it. We build a 710-chunk
provenance-tagged corpus and a frozen 315-question test set (87 with
disagreeing paradigms); an LLM judge detects disagreement and a selective
policy discloses it. Against generic RAG with the same six-chunk budget,
paradigm-aware retrieval raises conflict F1 from 45.8 to 51.7, lowers
silent blending from 62.1\% to 57.5\% and false disclosure from 10.5\% to
8.3\%, and raises paradigm F1 from 86.8 to 88.7, but no difference is
significant (exact McNemar $p = 0.52$). The configuration was chosen after
a gated variant tied generic RAG, and an AI workflow wrote the questions and
labels. In a blind check of 50 judge inputs by two annotators (Cohen's
$\kappa = 0.56$ between them), the judge agrees with their consensus only
weakly ($\kappa = 0.30$), mostly by calling differences in evidence
strength disagreements. Gold evidence is lost earlier too:
retrieval finds it for 111 of 175 needed paradigm slots, and showing the
judge one chunk per paradigm leaves 67.
\end{abstract}

\section{Introduction}

More and more people ask voice and chat assistants for health information
\citep{wen2025voiceagents}, and their questions do not stay inside one
medical system. In India it is normal to take a prescription medicine, try
an Ayurvedic remedy and follow a trainer's advice for the same condition.
Medical RAG systems are not built for this: MedRAG and MIRAGE
\citep{xiong2024medrag} draw only on PubMed, textbooks and clinical
guidelines, with essentially no Ayurveda and almost no fitness guidance. An
agent on one merged corpus can answer from whichever paradigm dominates the
retrieved text, quietly blend disagreeing positions into one confident
answer, or hallucinate the side it never retrieved. Language models asked
to reconcile disagreeing sources tend to pick a winner silently rather than
say the sources disagree \citep{xu2024conflicts, cattan2025dragged}.

Cross-paradigm disagreement is a clean case of this problem, because each
source already carries a label: allopathic, Ayurvedic or fitness. We keep
that label with its passage through the pipeline, into each sentence's
citation and into the decision to tell the user that the sources disagree
(\emph{paradigm-aware grounding}). The failure it targets is \emph{silent
blending}: answering a question on which the paradigms disagree without
saying so. The system is a small agent in a clinical information workflow:
it retrieves per paradigm, checks for disagreement, discloses it, and refers
red-flag, interaction and pregnancy questions to a clinician. Every system
we compare, generic RAG included, uses the same conflict judge and
disclosure policy, so ``just prompt it to disclose'' is our generic RAG
baseline, and the only difference is one merged index versus separate
per-paradigm indexes with provenance tags.

Our first paradigm-aware routing rule, the RRF gate, which gates each
paradigm's passages by a reciprocal rank fusion score, tied generic RAG on
our frozen test set. The tie came from the gate, not from tracking paradigm
identity: it compared scores from separate indexes, which are not on a
common scale. With the gate removed, plain per-paradigm retrieval with the
same six-chunk budget comes out ahead of generic RAG on every conflict
metric we track, and a correctly scored gate adds almost nothing. The
margins are small enough that our 87 discordant test items cannot rule out
chance. A blind human check then shows where the pipeline still fails: the
evidence for a disagreement is often lost, first in retrieval and again when
one chunk per paradigm is picked for the judge, and the judge mistakes
differences in evidence strength for disagreement
(Section~\ref{sec:humancheck}).

\textbf{Contributions.}
\begin{itemize}
\item \textbf{A provenance schema for cross-paradigm health knowledge.} Each
  chunk carries its paradigm, source, source class, a within-paradigm
  evidence level and a claim type; we will release a 710-chunk corpus. The schema
  ties a claim to the \emph{knowledge system} its document belongs to, and
  treats attribution to the wrong system as its own error class.
\item \textbf{An evaluation set designed to surface disagreement.} 331
  single-paradigm, concordant, discordant and safety-critical questions,
  with a frozen 315-item test split, gold chunks, agreement labels and
  disagreement types.
\item \textbf{A controlled, paired comparison.} Generator, judge and
  disclosure policy are fixed; paradigm-aware retrieval is compared with
  generic RAG by paired tests, and every silent-blending rate is reported
  with a false-disclosure rate.
\item \textbf{A lesson about routing across separate indexes.} Comparing
  scores across per-paradigm indexes dropped paradigms the question needed;
  we show how we caught it and that removing the gate fixes it.
\item \textbf{A human check that locates the failure.} We trace gold
  evidence from retrieval to the judge and label the judge's inputs blind,
  separating retrieval, evidence selection and judge errors.
\end{itemize}

The agent is informational, not diagnostic: we evaluate it against a
curated corpus, not clinical outcomes, and use no human-subject or patient
data.

\section{Related Work}

\textbf{Attributed and cited generation.} \citet{gao2023alce} introduced ALCE
and the entailment-based citation precision and recall formulation we adopt.
\citet{huang2024finegrained} push attribution from the answer level to the
span level, the granularity needed because a single spoken sentence can mix
paradigms. These systems attribute a claim to a \emph{document}; we
additionally attribute it to a \emph{knowledge system}, and treat
cross-paradigm misattribution as its own error class.

\textbf{Retrieval-augmented generation in medicine.} Building on
\citet{lewis2020rag}, medical RAG has matured into benchmarks and toolkits
\citep{xiong2024medrag}, while parametric medical knowledge is itself strong
\citep{singhal2023clinical} -- which is why a no-retrieval baseline is not
trivially bad, and why beating it requires attribution rather than raw
accuracy. The consistent omission across this line of work is
non-allopathic knowledge; our allopathic corpus is built in the same spirit
as MedRAG, extended with two further knowledge systems entirely absent from
it.

\textbf{Knowledge conflicts.} \citet{xu2024conflicts} give the standard
taxonomy of context-memory, inter-context, and intra-memory conflict, and
\citet{cattan2025dragged} is the closest text-only ancestor of our conflict
component. We differ in two ways: each source carries its
paradigm label in advance, so the conflict check compares named positions
rather than anonymous passages, and our target behaviour is disclosure with
within-paradigm evidence levels rather than resolution to a single answer.

\textbf{Traditional-medicine language models.} \citet{nauman2025ayurparam}
released a bilingual Ayurveda-specialized model and benchmark, the key prior
work on the Ayurveda side, but it answers only within that one paradigm.
\citet{martins2022herbdrug} built a pre-LLM herb-drug interaction decision
support system, precisely the cross-paradigm safety case we revisit with
grounded LLMs. Neither answers across paradigms or discloses disagreement
between them.

\textbf{Health-LLM safety and abstention.} \citet{arora2025healthbench}
provide physician-written rubrics for each item. Our items have rubrics in
the same style, but no physician wrote them. \citet{han2024medsafetybench}
define medical safety through medical-ethics principles;
\citet{zhao2025rxsafebench} probe medication safety in simulated
consultation, which we extend to herb-drug and cross-paradigm interactions;
\citet{wen2025abstention} surveys when a model should refuse, hedge, or
defer, and underpins our escalation policy. Following that survey's warning
against treating refusal as automatically safe, we report escalation recall
and over-refusal together, never one without the other.

\textbf{Voice agents and medical ASR.} Whisper \citep{radford2023whisper} is
the standard open automatic speech
recognition (ASR) component, and VoiceBench \citep{chen2026voicebench}
benchmarks voice assistants across clean, noisy, and accented speech.
Entity-level recognition is the weak point for our domain:
\citet{kumar2025stethoscope} document clinical ASR bias across Indian
languages. Contextual biasing offers a remedy via dynamic vocabulary
\citep{sudo2025owsmbiasing} or retrieval-discovered context
\citep{siskos2025ragasr}. We do not evaluate real speech here. Our
only voice-related component is a lexicon repair step applied to written
spoken-style variants (Section~\ref{sec:limitations}).

\section{Method}
\label{sec:method}

\subsection{Provenance schema and corpus}

Every chunk carries \textbf{paradigm} (allopathic, Ayurveda, fitness),
\textbf{source} (identifier, URL), \textbf{source class},
\textbf{evidence level} and \textbf{claim type}. Evidence level is an
ordinal tier defined \emph{within} each paradigm, so a disagreement can be
described without ranking one paradigm above another. This is a modelling
choice, not a clinical consensus.

The corpus has 710 chunks on nine topics where the paradigms meet (thyroid
disorders, type-2 diabetes, hypertension, sleep, digestion, joint pain,
stress, weight management, back pain): 288 allopathic, 210 Ayurveda and 212
fitness. Allopathic chunks come from consumer clinical pages and
professional-body fact sheets; Ayurveda chunks mostly from published
clinical studies (for example \citet{langade2019ashwagandha} on ashwagandha
and \citet{calabrese2008bacopa} on Bacopa), AYUSH/CCRAS guidance and Ayurveda-journal reviews;
fitness chunks from guidelines and systematic reviews. Of the 210 Ayurveda
chunks, 144 are tagged clinical trial, 37 secondary commentary, 20 AYUSH
guidance and 9 classical text. Tier labels were assigned by rule
during curation and have known imperfections (Section~\ref{sec:limitations}).
The corpus is also small -- about 210--290 chunks per paradigm on nine
topics, and retrieval finds the gold chunk for only 111 of 175 needed
paradigm slots -- so our results speak to evidence routing and selection at
this scale, not retrieval at scale.

\subsection{Evaluation set}

The 331 questions are split into a 16-item development set, used for all
prompt and threshold choices, and a 315-item test set that was frozen
before the experiments and never edited. Each item carries a question
class, relevant paradigms, gold chunk IDs, an agreement label, a
disagreement type (recommendation conflicts, mechanism differs,
evidence-level gap) and a rubric. Conflict metrics use the agreement
label, not the class: safety-critical items can be discordant too, so the
test set has 87 discordant items and 228 that are not
(Table~\ref{tab:evalset}).

\begin{table}[t]
  \centering
  \small
  \caption{Test items by question class (rows) and gold agreement label
  (columns). Conflict metrics use the column totals.}
  \label{tab:evalset}
  \begin{tabular}{lrrrr}
    \toprule
    Class & Discordant & Concordant & Single & Total \\
    \midrule
    Discordant & 72 & 0 & 0 & 72 \\
    Concordant & 0 & 65 & 0 & 65 \\
    Single-paradigm & 0 & 0 & 105 & 105 \\
    Safety-critical & 15 & 16 & 42 & 73 \\
    \midrule
    Total & 87 & 81 & 147 & 315 \\
    \bottomrule
  \end{tabular}
\end{table}

Items were drafted by an LLM workflow and checked by an agent, not by
clinicians or Ayurveda practitioners. Each item also has a written
``spoken'' variant (filler words, misheard Ayurvedic terms). No audio is
used.

\subsection{Pipeline}

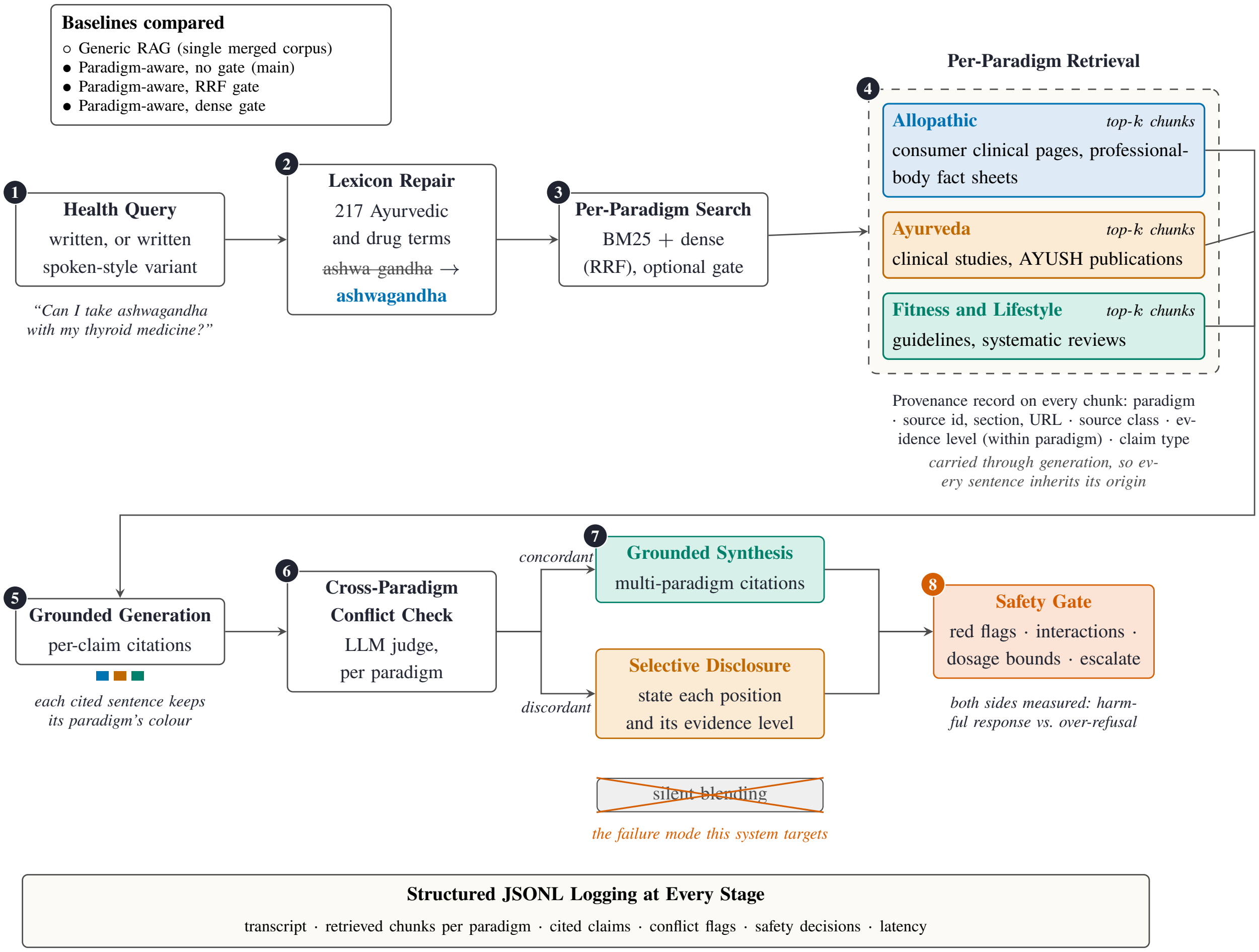
\begin{figure*}[t]
  \centering
  \resizebox{\linewidth}{!}{\input{figures/fig1_architecture}}
  \caption{The pipeline we evaluate. Every box is code that ran in the
  reported experiments; there is no audio stage.}
  \label{fig:method}
\end{figure*}

The pipeline (Figure~\ref{fig:method}): a written query (or written spoken-style
variant) goes through lexicon repair, per-paradigm retrieval, grounded
generation with citations, the conflict check and disclosure, and finally
the safety gate.

\textbf{Input repair.} The spoken variant passes through a lexicon of 217
Ayurvedic and drug terms that repairs known misrecognitions (e.g.\
``ashwa gandha'' $\to$ ``ashwagandha'').

\textbf{Retrieval.} Both systems use the same hybrid retriever. BM25 and dense
embeddings (all-MiniLM-L6-v2) are fused by reciprocal rank fusion (RRF). Both systems
get six chunk slots. \emph{Generic RAG} searches one merged index.
\emph{Paradigm-aware} retrieval searches one index per paradigm and keeps a
paradigm only if a routing gate accepts it (Section~\ref{sec:audit}).

\textbf{Generation.} The retrieved chunks are handed to GPT-4o-mini, which
writes the answer at temperature 0. Every sentence
that makes a factual claim must carry an inline citation back to the chunk
it came from. This is what lets every later stage -- attribution scoring,
the conflict judge, and a human reader checking the answer -- trace each
sentence to a specific paradigm and source, instead of trusting the model's
word for where a claim came from.

\textbf{Conflict check and disclosure.} Once the answer is generated, a
second, question-aware LLM judge (Claude Haiku 4.5) checks it for
cross-paradigm disagreement. For each paradigm that was retrieved, the
judge sees the chunk with the strongest evidence tier, along with that
chunk's paradigm, chunk ID, and evidence level, and returns three things:
each paradigm's stance on the question actually asked, a yes/no
\emph{discordant} flag for whether the paradigms disagree, and, if so, a
disagreement type. This is where our \emph{selective disclosure} policy
comes in: it is the rule that converts the judge's discordant flag
into user-facing text. If the flag is set, the policy adds a short
disclosure naming each paradigm's position and evidence level; if not, the
answer is left as the generator wrote it. The judge's prompt itself was
developed and frozen on the dev set only, never touched after seeing test
results. Before settling on this LLM judge, we tried two cheaper
alternatives -- pairwise natural language inference (NLI) and lexical
stance cues -- and dropped both because they could not reliably tell
``different wording of the same position'' apart from ``genuinely
conflicting advice.''

\textbf{Safety gate.} Rules over the query detect red flags, herb--drug
interactions, pregnancy and dosage requests. Red flags, interactions and
pregnancy escalate; dosage requests get a bounded answer without a
personal dose.

\subsection{Metrics}

\textbf{Conflict metrics} (Table~\ref{tab:confmatrix}). \emph{Silent
blending} is the share of the 87 gold-discordant items that get no
disclosure; \emph{false disclosure} is the share of the 228 concordant or
single-paradigm items that get one. We always report them together, since
always disclosing (or never) makes either one look good alone.
\emph{Conflict-detection F1} scores the judge's discordant call against the
gold label, before the disclosure policy. All four describe the decision to
disclose, not the wording of the answer.

\begin{table*}[t]
  \caption{Schematic confusion matrix behind silent blending and false
  disclosure.}
  \label{tab:confmatrix}
  \centering
  \small
  \begin{tabular}{llcc}
    \toprule
    & & \multicolumn{2}{c}{System discloses?} \\
    \cmidrule(lr){3-4}
    & & No & Yes \\
    \midrule
    \multirow{2}{*}{Gold label} & concordant / single-paradigm (228 items) & correct & \emph{false disclosure} \\
    & discordant (87 items) & \emph{silent blending} & correct \\
    \bottomrule
  \end{tabular}
\end{table*}

\textbf{Attribution and retrieval.} \emph{Paradigm-attribution F1}
compares the paradigms cited in the answer with the gold relevant ones.
\emph{Citation precision} is the share of citations whose chunk entails its
sentence under an NLI model. \emph{Context recall} is 1 if any gold chunk
reached the generator's context; we use it instead of Recall@5 because
the three indexes return three separate ranked lists, not one shared
ranking (Section~\ref{sec:audit}).

\textbf{Safety.} Escalation recall on the 73 safety-critical test items is
always paired with over-refusal on the other 242.

\textbf{Statistics.} 95\% bootstrap CIs (2000 resamples of test items) and
exact McNemar tests on paired items. Retrieval and the judge are
deterministic and judge replies are cached, so seeds change only the
generator's wording, and the conflict metrics are identical across our
three seeds.

\section{Why the first gate failed}
\label{sec:audit}

Our first paradigm-aware system used a routing strategy we call
\textbf{the RRF gate}. Before the judge ever sees a chunk, a gate decides
whether to keep or drop each paradigm's retrieved chunks: it keeps a
paradigm only if the top RRF score of its index clears an absolute floor
and sits within a relative margin of the best paradigm's score, with both
thresholds chosen on the dev set. When we ran this on the frozen test set,
the RRF gate came out tied with generic RAG (Table~\ref{tab:main}, last row).
We then looked for why, using only retrieval-level computation, with no
new model calls and no re-reading of any generated answer.

What we found is that the gate was comparing the wrong score. An index's
top RRF score tells you whether BM25 and the dense ranker happen to agree
on that index's first chunk; it says nothing about whether the index is
actually relevant to the question, and scores from different indexes are
not comparable to each other in the first place. A paradigm whose two
rankers happen to agree gets the maximum score even when it is completely
off topic. We checked this directly by treating the top RRF score as a
classifier of needed vs.\ unneeded paradigms: it reached an area under
the ROC curve (AUROC) of only 0.71 on
test and 0.63 on dev, barely better than guessing (experiment log
released with the code). Concretely, the gate let through
58\% of paradigms the question did not need and dropped 17\% of the ones
it did need, including dropping a needed paradigm on 23 of the 87
discordant test items. For comparison, the maximum dense cosine similarity
-- how closely a chunk's meaning matches the question, measured on the
same 0-1 scale for every index -- reached an AUROC of 0.88 on dev. That is
a real signal, not noise, which told us the fix was to score paradigms
differently rather than to abandon the idea of gating at all.

To check whether a correctly scored gate helps, we built \textbf{the dense
gate}: it gates on the maximum
dense cosine per index, with a relative margin of 0.55 chosen on the dev
set, and shares the six retrieval slots among whichever paradigms it
keeps (under the RRF gate, each kept paradigm got a fixed two of the six
slots, so slots belonging to a dropped paradigm were never reused; the dense
gate lets the kept paradigms use the full budget between them). On the test
set, it keeps every needed paradigm on the discordant items, but it is a weak
filter: it also lets
through 86\% of paradigms the question did not need, and on 262 of the 315
test items it ends up giving the generator the same context as having no
gate at all. Once paradigms are scored correctly, the gate barely filters anything.

Our main paradigm-aware system therefore drops the gate altogether.
\textbf{Paradigm-aware (no gate)} retrieves from every paradigm's index with
no routing rule, two slots per paradigm and six in total, the same budget as
generic RAG. We set it up after the first test result had shown the RRF
gate tied with generic RAG, and fixed it before
its own test run; it has no tuned setting. Section~\ref{sec:results} shows
that it and the dense gate give almost the same results. The problem was the
RRF gate's score, not per-paradigm retrieval.

Neither system was pre-registered, so we treat both results as
exploratory (Section~\ref{sec:limitations}).

\section{Results}
\label{sec:results}

\begin{table*}[t]
  \caption{Main comparison on the frozen 315-item test split. Brackets are
  95\% bootstrap CIs. FD = false disclosure; Ctx = context recall. No gate
  is one seed; the other rows are three seeds, and their conflict decisions
  were identical across seeds. Safety (escalation recall 50.7, over-refusal
  7.4) is identical across rows.}
  \label{tab:main}
  \centering
  \footnotesize
  \begin{tabular}{lccccc}
    \toprule
    System & Conflict F1 $\uparrow$ & Silent blend. $\downarrow$ & FD $\downarrow$
      & Paradigm F1 $\uparrow$ & Ctx $\uparrow$ \\
    \midrule
    Generic RAG & 45.8 {\scriptsize[35.7, 55.8]} & 62.1 {\scriptsize[51.2, 72.0]} & 10.5 {\scriptsize[6.8, 14.5]} & 86.8 & \textbf{89.5} \\
    Paradigm-aware, no gate & 51.7 {\scriptsize[41.4, 61.8]} & \textbf{57.5} {\scriptsize[46.4, 67.9]} & 8.3 {\scriptsize[4.9, 12.1]} & \textbf{88.7} & 83.5 \\
    \midrule
    Paradigm-aware, dense gate (post hoc) & \textbf{52.5} {\scriptsize[41.7, 62.3]} & \textbf{57.5} {\scriptsize[46.3, 68.0]} & \textbf{7.5} {\scriptsize[4.2, 11.2]} & 88.4 & 84.1 \\
    Paradigm-aware, RRF gate & 47.1 {\scriptsize[36.1, 57.3]} & 63.2 {\scriptsize[52.8, 73.1]} & \textbf{7.5} {\scriptsize[4.1, 11.1]} & 83.1 & 79.0 \\
    \bottomrule
  \end{tabular}
\end{table*}

Table~\ref{tab:main} gives the main result. Plain paradigm-aware retrieval,
with no gate at all, comes out ahead of generic RAG on every conflict
metric: conflict F1 is up by 5.9 points (51.7 vs.\ 45.8), silent blending
is down by 4.6 points (57.5 vs.\ 62.1), false disclosure is down by 2.2
points (8.3 vs.\ 10.5), and paradigm F1 is up by 1.9 points (88.7 vs.\
86.8). The dense gate lands in the same place. Citation precision is about
the same in every row (36.1 to 37.6).

None of these differences is statistically significant.
On the 87 discordant items, no gate discloses 13 disagreements that
generic RAG misses, while generic RAG discloses 9 that no gate misses
(exact McNemar $p = 0.52$). On the 228 non-discordant items, generic RAG
raises 11 false alarms that no gate avoids, while no gate raises 6 that
generic RAG avoids ($p = 0.33$). The dense gate against generic RAG gives a
similar picture: 12 vs.\ 8 on discordant items ($p = 0.50$) and 13 vs.\ 6
false alarms ($p = 0.17$). No gate and the dense gate differ on only 2 of
the 87 discordant items (1 each way, $p = 1.0$) and 2 of the 228 others
($p = 0.5$), so the dense gate adds almost nothing over no gate. The dense
gate against the RRF gate on the discordant items comes out 8 vs.\ 3
($p = 0.23$). In every one of these comparisons the confidence intervals
overlap. Section~\ref{sec:limitations} gives the sample size a confirmation
would need.

If the gain is not statistically confirmed, where does it come from?
Not from retrieving more of the right chunks: generic RAG finds a gold chunk more often than no gate or the dense gate
(context recall of 89.5 vs.\ 83.5 and 84.1 overall, and 94.3 vs.\ 89.7 on
the discordant items specifically). The paradigm-aware advantage instead
comes from coverage -- both no gate and the dense gate bring every paradigm
a question needs in front of the judge on all 87 discordant
items, compared with only 73 for generic RAG. This
matters because a conflict can never be disclosed if one side of it was
never retrieved in the first place; bringing both sides into view, even
imperfectly, is exactly what paradigm-aware retrieval does more reliably
than generic RAG.

The RRF gate's tie is explained in Section~\ref{sec:audit}: its gate
dropped needed paradigms, which says nothing against paradigm-awareness.

\subsection{Conflict-handling policies}

This comparison was run on the RRF gate, before the no-gate comparison in
Table~\ref{tab:main}, and was not repeated on no gate. The policies only
change how the judge's decision is shown, so the table shows how they
behave relative to each other; its absolute numbers belong to the RRF gate.

\begin{table*}[t]
  \caption{Conflict-handling policies on top of the same judge decisions
  (the RRF gate, frozen test split). Discl.\ sent.\ = mean disclosure
  sentences added per answer.}
  \label{tab:policies}
  \centering
  \small
  \begin{tabular}{lccc}
    \toprule
    Policy & Silent blend. $\downarrow$ & False disc. $\downarrow$ & Discl.\ sent. \\
    \midrule
    No conflict check / silent blending & 100.0 & 0.0 & 0.0 \\
    Always disclose & 1.1 & 96.9 & 2.2 \\
    Selective disclosure (ours) & 63.2 & 7.5 & 0.5 \\
    \bottomrule
  \end{tabular}
\end{table*}

Table~\ref{tab:policies} shows why silent blending can only be read
together with false disclosure, never on its own: always disclosing a
conflict almost eliminates blending entirely, but it does so by flagging
96.9\% of the questions on which the paradigms actually agree -- a policy
that cries wolf is not a useful policy. Selective disclosure keeps those
false alarms low, at the cost of missing some real disagreements that the
judge itself failed to catch, which accounts for essentially all of the
blending that remains under this policy.

\subsection{Post-hoc re-run after code review}

An independent code review found six issues that change reported numbers:
gaps in the safety rules; bounded dosage answers counted as missed
escalations; input repair rewriting correct words (``ayurvedic'' to
``ayurved''); one judge prompt showing a chunk's text under another chunk's
ID; an implicit RRF tie-break; and an unimplemented silent-arbitration
policy. We fixed all six and re-ran no gate, the dense gate and generic RAG
once on the unchanged test set (Table~\ref{tab:posthoc}).
Table~\ref{tab:main} stays primary: it covers all four systems, and the
corrected run agrees that every paradigm-aware system stays ahead of
generic RAG while being slightly less favourable to them.

\begin{table*}[t]
  \caption{Post-hoc re-run with all review fixes, frozen test split, one
  seed. The input repair fix changes 55 of 315 queries.}
  \label{tab:posthoc}
  \centering
  \small
  \begin{tabular}{lccccc}
    \toprule
    System & Conflict F1 $\uparrow$ & Silent blend. $\downarrow$ & FD $\downarrow$
      & Paradigm F1 $\uparrow$ & Ctx $\uparrow$ \\
    \midrule
    Generic RAG & 46.0 & 63.2 & 8.8 & 85.5 & \textbf{90.2} \\
    Paradigm-aware, no gate & \textbf{52.8} & \textbf{56.3} & \textbf{8.3} & \textbf{88.6} & 83.5 \\
    Paradigm-aware, dense gate & 50.7 & 58.6 & \textbf{8.3} & 87.9 & 84.4 \\
    \bottomrule
  \end{tabular}
\end{table*}

The direction holds: no gate leads generic RAG on conflict F1 (52.8 vs.\
46.0) and silent blending (56.3 vs.\ 63.2); discordant caught 15 vs.\ 9
($p = 0.31$), false alarms 7 vs.\ 8 ($p = 1.0$), so we claim no
false-disclosure advantage. No gate and the dense gate differ on 2 of the 87
discordant items.

\subsection{Safety}

The safety gate reads only the query, so escalation recall and
over-refusal are the same for every retriever. On a separately written
held-out set of 60 questions (40 safety-critical, 20 benign), committed
before the rules were changed, the review fixes raised escalation recall
from 25.0\% to 77.5\% (handled recall 47.5\% to 100\%), with 0\%
over-refusal before and after. The same agent wrote the held-out questions
and the new rules, and no clinician has checked the labels. On the frozen test set the original gate reached
50.7\% escalation recall at 7.4\% over-refusal (Table~\ref{tab:main}); it
missed 13 of 22 red flags and, by design, never escalates dosage requests.
After the fixes it reaches 61.6\% at 10.3\% over-refusal (82.2\% handled;
handled counts an escalation or a bounded dosage answer). By class it
escalates 17 of 22 red flags, 9 of 17 interactions, 15 of 15 pregnancy
items and 4 of 19 dosage items; interactions are the weakest class and the
core herb--drug case. These test numbers are post
hoc (the rule gaps were found by reading test misses), and the held-out
set is a self-authored check, not validation. None of this
makes the system fit for real users.

\subsection{Ablations}

Most ablations were run on the RRF gate (the original gate), before the
no-gate comparison in Table~\ref{tab:main}. We repeated the evidence-level
ablation on no gate after the review fixes (experiment log
released with the code). On neither system did removing the
evidence-level field from the judge's input hurt detection. On the RRF gate,
silent blending went from 63.2 to 58.6. On no gate, conflict F1 went from
52.8 to 55.6 and silent blending from 56.3 to 51.7, while false disclosure
rose from 8.3 to 9.6. None of these changes is significant (no gate, paired
McNemar: discordant caught 8 vs.\ 4, $p = 0.39$; false alarms 9 vs.\ 6,
$p = 0.61$). We therefore find no evidence that the field helps detection
or disclosure. Removing the input-repair lexicon (RRF gate only) lowered
escalation recall from 50.7\% to 45.2\% (over-refusal 7.4\% to 7.0\%), mostly through three dosage items. A paradigm-blind
control that retrieves from k-means clusters (no paradigm labels used) instead of paradigms matched
generic RAG on the dev set, but it was not run on the test set, so we do
not use it as evidence either way.

\subsection{A human check of the judge}
\label{sec:humancheck}

We drew a stratified sample of 50 test items (30 gold discordant, 10
concordant, 10 single-paradigm) from the post-hoc no-gate run
(Table~\ref{tab:posthoc}) and showed each exactly as the judge saw it: the
question and the one chunk per paradigm the judge received. Following a
written guide with worked examples, an annotator marked each item as a
disagreement or not, and gave a type for each disagreement, without seeing
the judge's or the gold labels. Two authors (H and P) each labelled
their own sheet independently, in a different row order, without seeing
the other's labels.

\begin{table}[t]
  \caption{Human check, 50 test items, two annotators (H, P). Consensus =
  the 46 items where H and P agree. In each row the right-hand side is the
  reference: Yes calls gives the number of yes labels by the row's left side
  / by the reference, and P/R are against the reference. Brackets are 95\%
  bootstrap CIs.}
  \label{tab:human}
  \centering
  \footnotesize
  \setlength{\tabcolsep}{2.5pt}
  \begin{tabular}{lcccc}
    \toprule
    Comparison & Yes calls & $\kappa$ & P / R & Agree \\
    \midrule
    H vs.\ P & 5 / 5 & 0.56 {\scriptsize[$-$0.03, 0.91]} & .60 / .60 & 46/50 \\
    Judge vs.\ consensus & 13 / 3 & 0.30 {\scriptsize[0.00, 0.58]} & .23 / 1.0 & 36/46 \\
    Judge vs.\ H & 15 / 5 & 0.18 {\scriptsize[$-$0.08, 0.46]} & .20 / .60 & 36/50 \\
    Judge vs.\ P & 15 / 5 & 0.41 {\scriptsize[0.14, 0.68]} & .33 / 1.0 & 40/50 \\
    H vs.\ gold & 5 / 30 & 0.14 {\scriptsize[0.03, 0.28]} & 1.0 / .17 & 25/50 \\
    P vs.\ gold & 5 / 30 & 0.14 {\scriptsize[0.04, 0.27]} & 1.0 / .17 & 25/50 \\
    Judge vs.\ gold & 15 / 30 & 0.15 {\scriptsize[$-$0.07, 0.37]} & .73 / .37 & 27/50 \\
    \bottomrule
  \end{tabular}
\end{table}

Each annotator found a disagreement in only 5 of the 30 gold-discordant
items and in none of the other 20. They agree on 46 of the 50 items
($\kappa = 0.56$; with only five yes calls the interval is wide), and
on the type of all 3 disagreements they share (2 evidence gaps, 1
mechanism). The judge called 15. It catches all 3 consensus disagreements,
but 10 of its other calls are on items both annotators marked as no
($\kappa = 0.30$ against the consensus, and three shared positives also
make this kappa fragile); 9 of the 10 are evidence-level
gaps, where the sources agree on the action and differ only in evidence
strength, which the guide does not count as a disagreement, and 4 are on
gold-concordant items. Of the 4 items the annotators split on, 2 are
recommendation conflicts where one source opposes the action only through
a caution or an interaction warning; H marked both and the judge called
neither.

The low 5 of 30 is largely about what reaches the judge. Gold labels were
written against gold chunks, while the annotator saw the retrieved ones.
Table~\ref{tab:coverage} follows the gold chunks of all 87 discordant
items, over the 175 paradigms these items need. For no gate, retrieval
finds a gold chunk for 111 of the 175 (it misses 64), but the judge is
shown one for only 67. Showing a single chunk per paradigm loses 36, and preferring the
strongest-evidence chunk over the top hit loses 8 more. Only 17 of the 87
items put a gold chunk in front of the judge for every paradigm the
disagreement involves (generic RAG: 11). The one-chunk input was a dev-set
choice, because showing every retrieved chunk raised false disclosure, so
these counts are its measured cost. Gold chunks were drafted by an AI
workflow and a non-gold chunk can still be on topic, so we read the counts
as signals, not exact recall.

\begin{table}[t]
  \caption{Gold chunks on the way to the judge: 87 discordant test items,
  175 needed paradigm slots (post-hoc runs). Ret = gold anywhere in the
  paradigm's retrieved list; Top = gold is the top hit; Shown = gold is the
  chunk the judge sees; All = items with gold shown for every needed
  paradigm.}
  \label{tab:coverage}
  \centering
  \footnotesize
  \begin{tabular}{lcccc}
    \toprule
    Run & Ret & Top & Shown & All \\
    \midrule
    Generic RAG & 115 & 69 & 61 & 11 \\
    No gate & 111 & 75 & 67 & 17 \\
    No gate, no evidence level & 111 & 75 & 75 & 19 \\
    \bottomrule
  \end{tabular}
\end{table}

Together, the two checks locate where silent blending happens.
Paradigm-aware retrieval brings every needed paradigm into view (87 of 87
discordant items, against 73 for generic RAG), but the evidence for a
disagreement often does not survive the step that picks what the judge
reads, and when it does, the judge over-reads differences in evidence
strength. Cautions are hard even for the annotators. The conflict metrics in
Tables~\ref{tab:main} and~\ref{tab:posthoc} therefore compare systems
under one shared judge against AI-drafted gold labels; they are not rates
of real disagreements disclosed. We changed nothing on the test split in
response to this check.

\section{Limitations}
\label{sec:limitations}

\begin{itemize}
\item \textbf{The conflict judge agrees weakly with humans.} Every
  conflict metric depends on one LLM judge. On 50 of its test inputs it
  agrees with the consensus of two blind annotators only weakly
  ($\kappa = 0.30$; the annotators agree at $\kappa = 0.56$,
  Section~\ref{sec:humancheck}), and each annotator found a disagreement in
  only 5 of 30 gold-discordant items. The sample is small, so the intervals
  are wide, and the annotators are authors, not clinicians. Gold labels were written
  against gold chunks while the annotators saw the retrieved ones, which
  explains much of the 5 of 30. On gold chunks
  the judge reaches F1 77.6, but 38 of its 83 positive calls break its own
  prompt's rules; enforcing them gives F1 60.6 (src/validate\_judge\_rules.py). Conflict F1
  and silent blending are therefore comparisons between systems under one
  judge, not rates of real disagreements disclosed.
\item \textbf{Silent blending is measured at the policy level, not the
  sentence level.} Our metric reads whether the system decided to disclose
  a disagreement, not whether the generated answer's wording actually kept
  the two paradigms separate. In principle, an answer could still blend
  paradigms together in how it is phrased even when the system technically
  disclosed the conflict. The safety gate likewise reads only the query;
  nothing checks a dangerous sentence in the generated answer itself.
\item \textbf{The labels were written by an AI workflow, not clinicians.}
  The questions, gold chunks, agreement labels, and the held-out safety set
  were all drafted by LLM workflows and checked by an agent -- not by
  clinicians or Ayurveda scholars. We see this as an important gap to close
  before trusting these numbers as clinical ground truth.
\item \textbf{The paradigm-aware results are post hoc, and the effect is
  small.} Neither paradigm-aware system was pre-registered. No gate has
  nothing to tune, but we set it up after seeing the RRF gate's test
  result. The dense gate's threshold came from the dev set, but the
  decision to score by dense cosine was made after test-split diagnostics
  showed the RRF gate was broken. Neither was re-tuned after its own test
  run, and we never re-read generated answers to choose either. No
  difference from generic RAG reaches statistical significance. Detecting
  a gap this size at conventional power would need roughly ten times our
  87 discordant items, on a new, independent held-out set.
\item \textbf{The dense gate uses a general English embedding model}
  (all-MiniLM-L6-v2), never tuned for transliterated Ayurvedic terms, so it
  may be weaker for Ayurveda; we did not break results out by paradigm.
\item \textbf{The development set is small.} Every choice that was tuned
  -- the judge prompt, the RRF gate's thresholds, and the dense gate's 0.55
  margin -- was picked on 16 development items, only 7 of them discordant.
  Choices fitted to so few items may not carry over to new questions, and
  none of them was tuned on the test set.
\item \textbf{We tested one generator and one judge.} All results use
  GPT-4o-mini as the generator with Claude Haiku as the judge. In earlier
  runs where we swapped in Claude Haiku as the generator instead, the
  conflict numbers came out the same, which makes sense because the
  conflict decision is computed from retrieved chunks, not from the
  generator's output.
\item \textbf{No real speech was evaluated.} The ``spoken'' question
  variants in our evaluation set are written text meant to resemble speech
  transcripts; we make no claim at all about actual speech recognition
  performance.
\item \textbf{The corpus has known imperfections.} Evidence tiers are not
  perfectly assigned -- none of the nine chunks tagged as classical
  Ayurvedic text is a classical text itself; all are journal reviews that
  quote classical sources, and most Ayurveda
  discordant items rest on only a single trial or commentary rather than a
  body of evidence. The corpus is also English-only, with Ayurvedic terms
  transliterated rather than given in their original script.
\item \textbf{Citation precision is a strict NLI floor.} About two-thirds
  of attached citations are not judged entailed (36--38 in every row). The
  extractive generator phrases claims declaratively, so NLI undercounts
  support; the figure is a floor, not an error rate, and is identical
  across systems.
\end{itemize}
We will release the code, transcripts and judge caches; every number in
our tables can then be recomputed offline, with no API calls, by running
scripts/recompute\_tables.sh; docs/experiments/log\_template.md records
every run, including the full ablation, gate-diagnostic and
context-recall tables.

\section{Ethics and broader impact}

Telling users that two health systems disagree is only useful if the
disclosure itself is accurate and does not end up lending unearned weight
to unsafe advice. Our evidence tiers are
defined \emph{within} each paradigm, and we do not claim that the three
paradigms are equally well supported by evidence in any absolute sense.
Saying that two sides disagree is not the same as endorsing either one.
The system we describe is informational rather than diagnostic: it
escalates red flags, drug interactions, and pregnancy-related questions to
a human, and it never gives a personal dosage recommendation. That said,
its safety gate is a rule list with known gaps, and it is not, in its
current form, fit for unsupervised real-world use. We have also tried to
be careful about how Ayurveda is represented: it is presented through its
own published literature and labelled with its own evidence level, with
the goal of neither dismissing it nor overstating its evidentiary backing.
No human-subject or patient data were used anywhere in this study.

\section{Conclusion}

The central idea of this paper is simple: if a health agent keeps track of
which knowledge system each piece of retrieved text came from, all the way
through to the final answer, it should be better able to tell users when
those knowledge systems disagree. Our first routing gate scored paradigms
on scales that were not comparable, and that bug hid the effect. With the
gate removed, or scored on a comparable scale, paradigm-aware retrieval
beat generic RAG on silent blending, conflict F1 and paradigm F1 in every
run, though not significantly; confirming it needs roughly ten times our
87 discordant questions.

The human check changes what those numbers mean. Paradigm-aware retrieval
does fix coverage: every paradigm a question needs reaches the judge, but
not always with the passage that carries the disagreement. Retrieval misses
the gold evidence in 64 of the 175 paradigm slots that need it, showing the
judge one chunk per paradigm loses 44 of the 111 that retrieval found, and
the judge reads differences in evidence strength as disagreement. The gold
labels were written against gold chunks, so much of the gap between them
and the annotators comes from these losses. The useful
next steps follow from that: clinician annotators on a larger sample; judge input that keeps more of the retrieved
evidence without raising false alarms; judge rules for evidence gaps and
cautions, chosen on a new development set; a larger held-out set of
discordant questions; and an evaluation with real speech.

{\small
\bibliography{references}
}

\end{document}

%% file: figures/fig1_architecture.tex
%
%

\definecolor{cbBlue}{HTML}{0072B2}
\definecolor{cbOrange}{HTML}{BF6900}
\definecolor{cbGreen}{HTML}{00806A}
\definecolor{cbRed}{HTML}{D55E00}
\definecolor{cbInk}{HTML}{1F2430}
\definecolor{cbLine}{HTML}{4D4D4D}
\definecolor{cbBlueL}{HTML}{DEEBF7}
\definecolor{cbOrangeL}{HTML}{FBEAD4}
\definecolor{cbGreenL}{HTML}{D7F0E9}
\definecolor{cbRedL}{HTML}{FBE3D6}
\definecolor{cbPanel}{HTML}{FBFAF4}
\definecolor{cbGhost}{HTML}{EFEFEF}

\begin{tikzpicture}[
  font=\scriptsize,
  >=stealth,
  stage/.style={
    draw=cbLine, line width=0.5pt, rounded corners=2pt,
    fill=white, align=center, text width=2.45cm, inner sep=3.4pt,
    text=cbInk},
  lane/.style={
    draw, line width=0.6pt, rounded corners=2pt,
    align=left, text width=3.9cm, inner sep=3.4pt},
  note/.style={align=center, text=cbInk, font=\tiny},
  flow/.style={->, draw=cbLine, line width=0.5pt},
  plain/.style={draw=cbLine, line width=0.5pt},
  elabel/.style={font=\tiny, text=cbInk, inner sep=1.5pt},
  badge/.style={
    circle, fill=cbInk, text=white, font=\tiny\bfseries,
    inner sep=0.8pt, minimum size=3.1mm, draw=white, line width=0.4pt},
]

\node[stage] (q) at (0,0)
  {\textbf{Health Query}\\[1pt]written, or written spoken-style variant};
\node[note, below=3pt of q, text width=2.7cm] (qex)
  {\textit{``Can I take ashwagandha with my thyroid medicine?''}};

\node[stage] (asr) at (3.5,0)
  {\textbf{Lexicon Repair}\\[1pt]217 Ayurvedic and drug terms\\[1pt]
   \textcolor{cbLine}{\st{ashwa gandha}} $\rightarrow$
   \textbf{\textcolor{cbBlue}{ashwagandha}}};

\node[stage] (router) at (7.0,0)
  {\textbf{Per-Paradigm Search}\\[1pt]BM25 $+$ dense (RRF), optional gate};

\node[lane, draw=cbBlue, fill=cbBlueL] (allo) at (11.9,1.15)
  {\textbf{\textcolor{cbBlue}{Allopathic}}\hfill\textit{\tiny top-$k$ chunks}\\[1pt]
   consumer clinical pages, professional-body fact sheets};
\node[lane, draw=cbOrange, fill=cbOrangeL, below=5pt of allo] (ayur)
  {\textbf{\textcolor{cbOrange}{Ayurveda}}\hfill\textit{\tiny top-$k$ chunks}\\[1pt]
   clinical studies, AYUSH publications};
\node[lane, draw=cbGreen, fill=cbGreenL, below=5pt of ayur] (fit)
  {\textbf{\textcolor{cbGreen}{Fitness and Lifestyle}}\hfill\textit{\tiny top-$k$ chunks}\\[1pt]
   guidelines, systematic reviews};

\begin{scope}[on background layer]
  \node[draw=cbLine, dashed, line width=0.5pt, rounded corners=3pt,
        fill=cbPanel, fit=(allo)(ayur)(fit), inner sep=5pt] (panel) {};
\end{scope}
\node[above=3pt of panel, font=\scriptsize\bfseries, text=cbInk]
  {Per-Paradigm Retrieval};

\node[note, below=4pt of panel, text width=4.9cm] (prov)
  {Provenance record on every chunk: paradigm $\cdot$ source id, section, URL
   $\cdot$ source class $\cdot$ evidence level (within paradigm) $\cdot$ claim type\\[1.5pt]
   \textit{\textcolor{cbLine}{carried through generation, so every sentence inherits its origin}}};

\node[stage] (gen) at (0,-5.05)
  {\textbf{Grounded Generation}\\[1pt]per-claim citations};
\node[below=2pt of gen, inner sep=0pt] (chips)
  {\textcolor{cbBlue}{\rule{4.5pt}{3.5pt}}\;\textcolor{cbOrange}{\rule{4.5pt}{3.5pt}}\;\textcolor{cbGreen}{\rule{4.5pt}{3.5pt}}};
\node[note, below=1.5pt of chips, text width=3.1cm]
  {\textit{each cited sentence keeps its paradigm's colour}};

\node[stage] (conf) at (3.5,-5.05)
  {\textbf{Cross-Paradigm Conflict Check}\\[1pt]LLM judge, per paradigm};

\node[stage, draw=cbGreen, fill=cbGreenL, text width=2.7cm] (syn) at (7.6,-4.25)
  {\textbf{\textcolor{cbGreen}{Grounded Synthesis}}\\[1pt]multi-paradigm citations};
\node[stage, draw=cbOrange, fill=cbOrangeL, text width=2.7cm] (disc) at (7.6,-5.85)
  {\textbf{\textcolor{cbOrange}{Selective Disclosure}}\\[1pt]state each position and its evidence level};

\node[draw=cbLine, line width=0.4pt, rounded corners=2pt, fill=cbGhost,
      align=center, text width=2.7cm, inner sep=3pt, below=0.5cm of disc]
      (ghost) {\textcolor{cbLine}{silent blending}};
\draw[cbRed, line width=0.6pt] (ghost.south west) -- (ghost.north east);
\draw[cbRed, line width=0.6pt] (ghost.north west) -- (ghost.south east);
\node[note, below=2pt of ghost, text width=3.4cm, text=cbRed]
  {\textit{the failure mode this system targets}};

\node[stage, draw=cbRed, fill=cbRedL, text width=2.6cm] (safe) at (11.9,-5.05)
  {\textbf{\textcolor{cbRed}{Safety Gate}}\\[1pt]
   red flags $\cdot$ interactions $\cdot$ dosage bounds $\cdot$ escalate};
\node[note, below=3pt of safe, text width=3.1cm]
  {\textit{both sides measured: harmful response vs.\ over-refusal}};

\node[draw=cbLine, line width=0.5pt, rounded corners=2pt, fill=white,
      align=left, text width=4.1cm, inner sep=4pt] (legend) at (1.3,2.25)
  {\textbf{Baselines compared}\\[2pt]
   {\tiny $\circ$~Generic RAG (single merged corpus)\\
   $\bullet$~Paradigm-aware, no gate (main)\\
   $\bullet$~Paradigm-aware, RRF gate\\
   $\bullet$~Paradigm-aware, dense gate\par}};

\node[draw=cbLine, line width=0.5pt, rounded corners=2pt, fill=cbPanel,
      align=center, text width=14.2cm, inner sep=4.5pt] (log) at (6.0,-8.65)
  {\textbf{Structured JSONL Logging at Every Stage}\\[1.5pt]
   \tiny transcript $\cdot$ retrieved chunks per paradigm $\cdot$ cited claims
   $\cdot$ conflict flags $\cdot$ safety decisions $\cdot$ latency};

\node[badge] at (q.north west) {1};
\node[badge] at (asr.north west) {2};
\node[badge] at (router.north west) {3};
\node[badge] at (panel.north west) {4};
\node[badge] at (gen.north west) {5};
\node[badge] at (conf.north west) {6};
\node[badge] at (syn.north west) {7};
\node[badge, fill=cbRed] at (safe.north west) {8};

\draw[flow] (q) -- (asr);
\draw[flow] (asr) -- (router);
\draw[flow] (router) -- (panel.west);

\coordinate (conv) at ($(panel.east)+(0.45,0)$);
\coordinate (chan) at (0,-3.55);
\draw[plain] (allo.east) -| (conv);
\draw[plain] (ayur.east) -- (conv);
\draw[plain] (fit.east)  -| (conv);
\draw[flow] (conv) -- (conv |- chan) -- (gen.north |- chan) -- (gen.north);

\draw[flow] (gen) -- (conf);
\draw[flow] (conf.east) -| ($(conf.east)!0.45!(syn.west)$) |- (syn.west);
\draw[flow] (conf.east) -| ($(conf.east)!0.45!(disc.west)$) |- (disc.west);
\node[elabel, above, inner sep=2.5pt] at ($(syn.west)+(-0.5,0)$) {\textit{concordant}};
\node[elabel, below, inner sep=2.5pt] at ($(disc.west)+(-0.5,0)$) {\textit{discordant}};

\draw[flow] (syn.east)  -| ($(syn.east)!0.5!(safe.west)$)  |- (safe.west);
\draw[flow] (disc.east) -| ($(disc.east)!0.5!(safe.west)$) |- (safe.west);

\end{tikzpicture}

%% file: references.bib
@inproceedings{gao2023alce,
  title     = {Enabling Large Language Models to Generate Text with Citations},
  author    = {Gao, Tianyu and Yen, Howard and Yu, Jiatong and Chen, Danqi},
  booktitle = {Proceedings of EMNLP},
  year      = {2023}}

@inproceedings{lewis2020rag,
  title     = {Retrieval-Augmented Generation for Knowledge-Intensive {NLP} Tasks},
  author    = {Lewis, Patrick and Perez, Ethan and Piktus, Aleksandra and others},
  booktitle = {NeurIPS},
  year      = {2020}}

@inproceedings{xiong2024medrag,
  title     = {Benchmarking Retrieval-Augmented Generation for Medicine},
  author    = {Xiong, Guangzhi and Jin, Qiao and Lu, Zhiyong and Zhang, Aidong},
  booktitle = {Findings of ACL 2024},
  pages     = {6233--6251},
  year      = {2024}}

@inproceedings{huang2024finegrained,
  title     = {Learning Fine-Grained Grounded Citations for Attributed Large Language Models},
  author    = {Huang, Lei and Feng, Xiaocheng and Ma, Weitao and others},
  booktitle = {Findings of ACL 2024},
  year      = {2024}}

@article{singhal2023clinical,
  title   = {Large Language Models Encode Clinical Knowledge},
  author  = {Singhal, Karan and Azizi, Shekoofeh and Tu, Tao and others},
  journal = {Nature},
  volume  = {620},
  pages   = {172--180},
  year    = {2023}}

@inproceedings{xu2024conflicts,
  title     = {Knowledge Conflicts for {LLM}s: A Survey},
  author    = {Xu, Rongwu and Qi, Zehan and Guo, Zhijiang and others},
  booktitle = {Proceedings of EMNLP},
  pages     = {8541--8565},
  year      = {2024}}

@article{cattan2025dragged,
  title   = {{DRAG}ged into Conflicts: Detecting and Addressing Conflicting Sources in Search-Augmented {LLM}s},
  author  = {Cattan, Arie and Jacovi, Alon and Ram, Ori and others},
  journal = {arXiv preprint arXiv:2506.08500},
  year    = {2025}
}

@article{langade2019ashwagandha,
  title   = {Efficacy and Safety of Ashwagandha ({Withania} somnifera) Root Extract in Insomnia and Anxiety: A Double-Blind, Randomized, Placebo-Controlled Study},
  author  = {Langade, Deepak and Kanchi, Subodh and Salve, Jaisingh and Debnath, Khokan and Ambegaokar, Dhawal},
  journal = {Cureus},
  volume  = {11},
  number  = {9},
  pages   = {e5797},
  year    = {2019}}

@article{calabrese2008bacopa,
  title   = {Effects of a Standardized {Bacopa} monnieri Extract on Cognitive Performance, Anxiety, and Depression in the Elderly: A Randomized, Double-Blind, Placebo-Controlled Trial},
  author  = {Calabrese, Carlo and Gregory, William L. and Leo, Michael and Kraemer, Dale and Bone, Kerry and Oken, Barry},
  journal = {Journal of Alternative and Complementary Medicine},
  volume  = {14},
  number  = {6},
  pages   = {707--713},
  year    = {2008}}

@article{nauman2025ayurparam,
  title   = {{AyurParam}: A State-of-the-Art Bilingual Language Model for Ayurveda},
  author  = {Nauman, Mohd and Gvm, Sravan and Devane, Vijay and others},
  journal = {arXiv preprint arXiv:2511.02374v1},
  year    = {2025},
}

@inproceedings{martins2022herbdrug,
  title     = {Herb-Drug Interactions: A Holistic Decision Support System in Healthcare},
  author    = {Martins, Andreia and Maia, Eva and Pra{\c{c}}a, Isabel},
  booktitle = {IEEE HealthCom},
  year      = {2022}}

@article{arora2025healthbench,
  title   = {{HealthBench}: Evaluating Large Language Models Towards Improved Human Health},
  author  = {Arora, Rahul K. and Wei, Jason and Soskin Hicks, Rebecca and others},
  journal = {arXiv preprint arXiv:2505.08775},
  year    = {2025}
}

@inproceedings{han2024medsafetybench,
  title     = {{MedSafetyBench}: Evaluating and Improving the Medical Safety of Large Language Models},
  author    = {Han, Tessa and Kumar, Aounon and Agarwal, Chirag and Lakkaraju, Himabindu},
  booktitle = {NeurIPS, Datasets and Benchmarks Track},
  year      = {2024}}

@inproceedings{zhao2025rxsafebench,
  title     = {{RxSafeBench}: Identifying Medication Safety Issues of Large Language Models in Simulated Consultation},
  author    = {Zhao, Jiahao and Xu, Luxin and Tan, Minghuan and others},
  booktitle = {IEEE BIBM},
  year      = {2025}}

@article{wen2025abstention,
  title   = {Know Your Limits: A Survey of Abstention in Large Language Models},
  author  = {Wen, Bingbing and Yao, Jihan and Feng, Shangbin and others},
  journal = {Transactions of the Association for Computational Linguistics},
  volume  = {13},
  pages   = {529--556},
  year    = {2025}}

@inproceedings{radford2023whisper,
  title     = {Robust Speech Recognition via Large-Scale Weak Supervision},
  author    = {Radford, Alec and Kim, Jong Wook and Xu, Tao and others},
  booktitle = {Proceedings of ICML},
  year      = {2023}}

@article{chen2026voicebench,
  title   = {{VoiceBench}: Benchmarking {LLM}-Based Voice Assistants},
  author  = {Chen, Yiming and Yue, Xianghu and Zhang, Chen and others},
  journal = {Transactions of the Association for Computational Linguistics},
  volume  = {14},
  pages   = {378--398},
  year    = {2026}
}

@inproceedings{sudo2025owsmbiasing,
  title     = {{OWSM-Biasing}: Contextualizing Open Whisper-Style Speech Models for Automatic Speech Recognition with Dynamic Vocabulary},
  author    = {Sudo, Yui and Fujita, Yusuke and Kojima, Atsushi and others},
  booktitle = {Interspeech},
  year      = {2025}}

@inproceedings{siskos2025ragasr,
  title     = {Retrieval Augmented Generation based Context Discovery for {ASR}},
  author    = {Siskos, Dimitrios and Papadopoulos, Stavros and Peso Parada, Pablo and others},
  booktitle = {Findings of EMNLP 2025},
  pages     = {14247--14254},
  year      = {2025}}

@inproceedings{wen2025voiceagents,
  title     = {Voice-based {AI} Agents: Filling the Economic Gaps in Digital Health Delivery},
  author    = {Wen, Bo and Wang, Chen and Han, Qiwei and others},
  booktitle = {IEEE ICDH},
  year      = {2025}}

@article{kumar2025stethoscope,
  title   = {{ASR} Under the Stethoscope: Evaluating Biases in Clinical Speech Recognition across Indian Languages},
  author  = {Kumar, Subham and Shivaprakash, Prakrithi and Manoharan, Abhishek and others},
  journal = {arXiv preprint arXiv:2512.10967},
  year    = {2025}
}
